\documentclass{article}
\usepackage{iclr2027_conference,times}
\usepackage[T1]{fontenc}
\usepackage{amsmath}
\usepackage{booktabs}
\usepackage{pgfplots}
\pgfplotsset{compat=1.17}
\usepackage[hidelinks]{hyperref}
\usepackage{url}
\newcommand{\doi}[1]{doi: \href{https://doi.org/#1}{\nolinkurl{#1}}}

\newif\ifpreprint
\preprinttrue
\ifpreprint\iclrfinalcopy\fi
\newcommand{\codelink}{\ifpreprint\url{https://github.com/Mister-Raggs/cascade-scenario-retrieval}\else an anonymous
repository in the supplementary material\fi}
\newcommand{\toollink}{\ifpreprint\url{https://github.com/Mister-Raggs/retriewell}\else an anonymous repository\fi}
\newcommand{\theauthors}{\ifpreprint author\else authors\fi}

\title{How Much of a Retrieval Gain Is Noise?}
\author{Raghav Kachroo\\
Independent Researcher\\
\texttt{rkachroo@ucsd.edu}}

\begin{document}
\maketitle
\ifpreprint\lhead{Preprint}\fi

\begin{abstract}
How much evidence does a retrieval benchmark provide when dozens of queries describe the same video? A model that
retrieves a video for one caption often succeeds on its other captions too. Treating those captions as independent can
make differences between models appear more convincing than they are.

We measure this effect across four multimodal retrieval benchmarks. On MSVD, 27{,}763 test captions describe just 670
videos. Grouping captions by video increases standard errors by a median factor of 3.4 across model pairs, and four of
ten comparisons between fine-tuned models lose statistical significance. On a driving-scenario benchmark built from
paraphrases, standard errors increase by a factor of 2.9. The effect is smaller on COCO and Flickr30k, where each image
has five captions. Even so, the median difference detectable with 80\% power between fine-tuned models on Flickr30k is
about 1.8 Recall@1 points.

Retraining with a different random seed can also reverse which model performs better. We explain how to account for
both sources of uncertainty and release an open-source tool for comparing retrieval systems.
\end{abstract}

\section{Introduction}
MSVD contains 27{,}763 test captions describing 670 videos. Suppose one model retrieves a particular video for most of
its forty captions and another model misses it. That single video contributes dozens of wins to the comparison. How
much independent evidence do those wins provide?

Less than their number suggests. Captions of one video describe the same footage, so a model that handles the video
tends to succeed on most of its captions, and wins and losses cluster within videos. What matters for a comparison is
the paired outcome on each caption. If both models fail on a hard video, it contributes no difference at all; the
dependence comes from videos that one model handles and the other does not. Counting every caption as an independent
observation then overstates the evidence. Image benchmarks have the same structure with five captions per image, and
template-generated benchmarks describe one scenario in many ways.

We ran into this in the CASCADE driving-scenario challenge \citep{cascade2026}. Our development set had 711 queries but
only 71 distinct scenarios, 64 of them with eleven paraphrases each. Three ideas we rejected on that set later passed on
3{,}108 validation queries from 298 unseen scenarios, among them our largest single gain.

The statistics needed here are standard \citep{kish1965,cameron2015} and have been applied to language-model evaluation
\citep{miller2024}. This note measures what they change for image and video retrieval, through three questions:
\begin{enumerate}\setlength{\itemsep}{0pt}\setlength{\parskip}{0pt}
\item How much does treating queries as independent overstate precision? (Section~\ref{sec:inflation})
\item How large an improvement can these benchmarks reliably detect? (Section~\ref{sec:power})
\item How much can repeated training change which model looks better? (Section~\ref{sec:seeds})
\end{enumerate}

\section{Setup}
\textbf{Terms.} An \emph{item} is what a query is about: an image, a video or a driving scenario. A \emph{query} is one
caption or paraphrase of an item. A \emph{checkpoint} is one trained model, a \emph{recipe} is the training procedure
that produces checkpoints, and a \emph{seed} is one training run of a recipe, with its own random initialization and
data order.

\textbf{Benchmarks.} CASCADE: 3{,}108 validation queries, which are paraphrases of 298 scenarios, and a development
set of 711 queries in 71 scenarios. COCO 5k: 5{,}000 images and 25{,}010 captions \citep{lin2014coco}. Flickr30k 1k:
1{,}000 images and 5{,}000 captions \citep{young2014flickr}. MSVD: 670 test videos and 27{,}763 captions, 21--81 per
video \citep{chen2011msvd}; 12 frames per video, averaged. COCO and Flickr30k use the Karpathy splits
\citep{karpathy2015}, MSVD its standard split. We score text-to-image (or
text-to-video) R@1 with the benchmarks' original relevance labels; CASCADE uses R-Precision.

\textbf{Models.} 16 public zero-shot OpenCLIP models \citep{cherti2023openclip}; five ViT-B/16 models from different
pretraining families, each fine-tuned once on Flickr30k and once on MSVD (their COCO results are zero-shot transfer
from Flickr30k training); and seed studies with three ViT-B/32 recipes on Flickr30k and two ViT-B/16 recipes on MSVD,
10 seeds each. In all, 71 fine-tuning runs.

\textbf{Paired differences.} To compare systems A and B, we record for each query $q$ whether each retrieves a relevant
item at rank 1 and take $d_q = h_A(q) - h_B(q)$: 0 when both succeed or both fail, $+1$ when only A succeeds and $-1$
when only B does. The mean of $d_q$ is the R@1 gap.

\textbf{Grouped standard errors.} The \emph{naive} standard error, $s_d/\sqrt{n}$, treats the $n$ queries as
independent. The \emph{grouped} (cluster-robust) standard error sums $d_q$ within each item before measuring the
spread, so an item counts as one unit however many queries it has \citep{cameron2015}. We report the \emph{inflation}
$\mathrm{SE}_{\text{grouped}}/\mathrm{SE}_{\text{naive}}$, a ratio of standard errors: 3.4 means the grouped standard
error is 3.4 times the naive one. With $m$ queries per item whose differences correlate by $\rho$, and items of similar
size, it is about $\sqrt{1+(m-1)\rho}$, the square root of the design effect \citep{kish1965}.

\textbf{Detectable difference.} The detectable difference is the true improvement that a comparison would detect in
about 80\% of repeated experiments at the 5\% significance level, about $2.8\times$ the grouped standard error of the
difference. Smaller means a more sensitive comparison. It describes the evaluation, not a result: it is neither the
observed gap nor its 95\% interval, a smaller observed gap can still be significant, and a larger one is not guaranteed
to be. Because it depends on how often two models disagree, it varies between model pairs, so we report medians over
pairs.

\textbf{Training randomness.} A comparison of two checkpoints asks whether those particular models differ on new test
items. A claim that one recipe beats another also averages over training runs, and if it is meant to hold for new test
items it must account for both sources of variation \citep{sellam2022multiberts,bouthillier2021variance}. For recipe
comparisons we report intervals from a multi-bootstrap that resamples seeds and items together
\citep{sellam2022multiberts}. Seed $i$ of every recipe uses the same random seed and data order, so the bootstrap
resamples seed \emph{pairs}.

\textbf{Checks.} In simulations with a known answer, grouped intervals had nominal coverage (0.945--0.962) and naive
ones fell short. The zero-shot study was rerun on different hardware with identical conclusions. Analysis rules were
fixed in code before results were seen.

\section{Results}

\subsection{How much do grouped queries change uncertainty?}\label{sec:inflation}
\textbf{Many queries per item.} On CASCADE's validation set, a scenario's paraphrases score almost identically
(intraclass correlation 0.95), so 3{,}108 queries behave like about 300. For differences between three systems, grouped
standard errors are $2.9\times$ the naive ones: for comparing systems, a scenario's 11 paraphrases carry about as much
information as 1.2 independent queries. We re-checked two changes we had adopted after they passed a per-query test on
the development set. Neither is distinguishable from zero once queries are grouped by scenario (Table~\ref{tab:cascade}).

\begin{table}[htbp]
\centering
\caption{Two adopted CASCADE changes, re-checked on the 711 development queries (71 scenarios): mean per-query gain in
R-Precision, with 95\% intervals treating queries as independent and grouping them by scenario.}
\label{tab:cascade}
\begin{tabular}{lccc}
\toprule
Change & Gain & Queries independent & Grouped by scenario \\
\midrule
Motion model & $+0.0071$ & [$+0.0032$, $+0.0111$] & [$-0.0041$, $+0.0183$] \\
Parser v2 & $+0.0026$ & [$+0.0009$, $+0.0043$] & [$-0.0010$, $+0.0063$] \\
\bottomrule
\end{tabular}
\end{table}

MSVD shows the same with human-written captions: grouped standard errors are $3.4\times$ the naive ones (median over
model pairs; Table~\ref{tab:power}). The design effect computed beforehand from COCO's correlation predicted
$2.9\times$, which matches MSVD only after the 13\% of captions that repeat an earlier caption of the same video word
for word are removed ($2.9\times$); the repeats explain the difference. Grouping by YouTube source (522 sources for 670
clips) instead of by clip changes the standard error by 0--3\%. Between fine-tuned models, 4 of 10 pairs are
significant only under the naive calculation.

\textbf{Five captions per image.} Five captions written by different people carry more independent information, so
grouping widens standard errors by only $1.2$--$1.3\times$ on COCO and Flickr30k. Inflation depends on both the number
of queries per item and how strongly their outcomes go together.

\subsection{How small an improvement can we detect?}\label{sec:power}
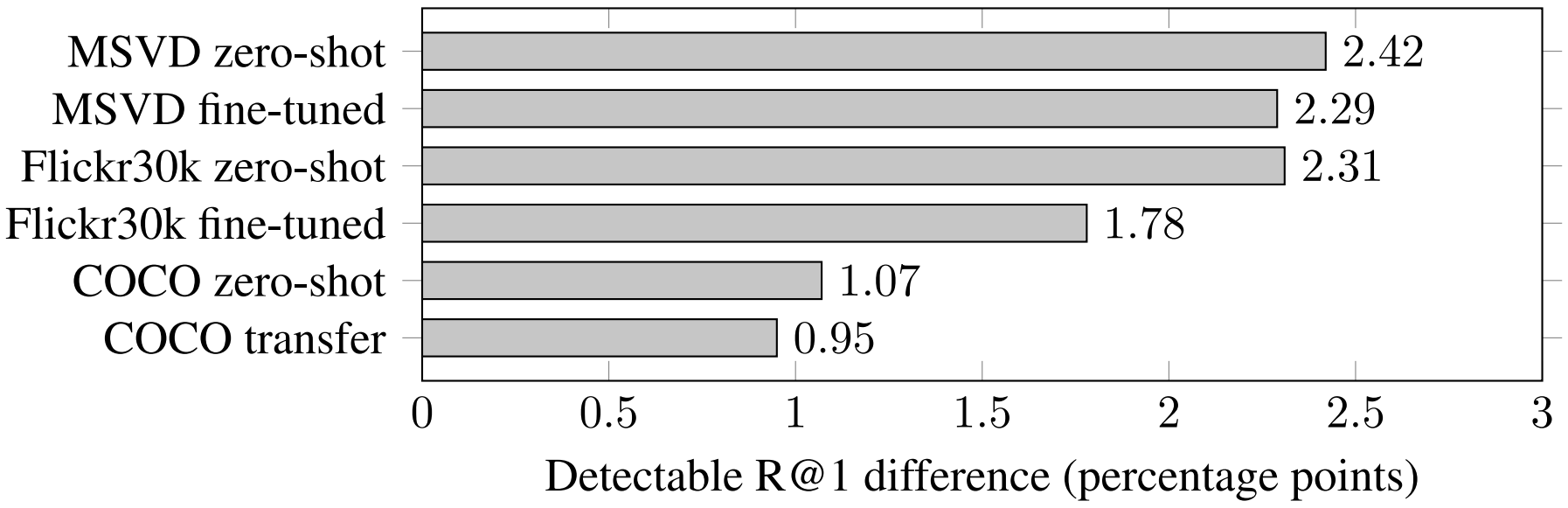
\begin{figure}[htbp]
\centering
\begin{tikzpicture}
\begin{axis}[xbar, width=0.72\linewidth, height=4.4cm, xmin=0, xmax=3,
  xlabel={Detectable R@1 difference (percentage points)},
  symbolic y coords={COCO transfer,COCO zero-shot,Flickr30k fine-tuned,Flickr30k zero-shot,MSVD fine-tuned,MSVD zero-shot},
  ytick=data, nodes near coords, bar width=8pt, enlarge y limits=0.15, fill=gray!45, draw=black]
\addplot[fill=gray!45, draw=black] coordinates {(0.95,COCO transfer) (1.07,COCO zero-shot) (1.78,Flickr30k fine-tuned) (2.31,Flickr30k zero-shot) (2.29,MSVD fine-tuned) (2.42,MSVD zero-shot)};
\end{axis}
\end{tikzpicture}
\caption{How large a retrieval improvement can each benchmark detect? The true R@1 difference detected 80\% of the
time at the 5\% level with queries grouped by item, median over model pairs. Lower values mean a more sensitive
comparison; individual pairs vary.}
\label{fig:mde}
\end{figure}

Modest inflation does not mean high power. Flickr30k's test split has only 1{,}000 images, so a typical pair of
fine-tuned models must differ by about 1.8 R@1 points to be detected (median over 10 pairs; Table~\ref{tab:power},
Figure~\ref{fig:mde}). COCO, five times larger, needs about 1.0. On MSVD, grouping is the main reason the detectable
difference is about 2.3 points. Smaller gaps can still reach significance, but most of the time they will not. Pairs
that disagree on fewer queries have smaller detectable differences, so these are typical values, not fixed thresholds.

\begin{table}[htbp]
\centering
\caption{Grouped versus naive inference, text-to-image (MSVD: text-to-video) R@1. Inflation: grouped over naive
standard error. Detectable difference: R@1 percentage points at 80\% power and the 5\% level. Both are medians over
model pairs. ``Naive only'': pairs significant at 5\% under the naive standard error but not the grouped one. COCO
transfer: models fine-tuned on Flickr30k.}
\label{tab:power}
\begin{tabular}{llccc}
\toprule
Benchmark & Models (pairs) & Inflation & Detectable difference & Naive only \\
\midrule
Flickr30k & zero-shot (120) & $1.31\times$ & 2.3 & 3 \\
Flickr30k & fine-tuned (10) & $1.19\times$ & 1.8 & 2 \\
COCO & zero-shot (120) & $1.31\times$ & 1.1 & 0 \\
COCO & transfer (10) & $1.27\times$ & 1.0 & 1 \\
MSVD & zero-shot (120) & $3.36\times$ & 2.4 & 12 \\
MSVD & fine-tuned (10) & $3.35\times$ & 2.3 & 4 \\
\bottomrule
\end{tabular}
\end{table}

\subsection{How much does retraining change the result?}\label{sec:seeds}
Table~\ref{tab:seeds} compares three ViT-B/32 recipes trained on Flickr30k with ten seeds each: R0 (learning rate
$10^{-5}$, 5 epochs), R1 (doubled learning rate) and R2 (twice the epochs). Averaged over ten seeds, R0 and R2 differ by
0.28 points. When we compare one run of each, 27\% of the single-run pairings order the two recipes opposite to the
ten-seed averages. The ten-seed average is itself an estimate, and its interval includes zero, so this measures how
unstable single-run orderings are, not how often one would pick a truly worse recipe. Where the recipes clearly differ
(R0 vs R1, R1 vs R2), no single-run pairing reverses the order.

\begin{table}[htbp]
\centering
\caption{ViT-B/32 recipes trained on Flickr30k, 10 seeds each (R0: learning rate $10^{-5}$, 5 epochs; R1: doubled
learning rate; R2: twice the epochs). Seed $i$ of every recipe shares its random seed and data order, so seeds are
paired. R@1 difference (percentage points) with 95\% interval from a multi-bootstrap resampling seed pairs and images
together. COCO: zero-shot transfer of the same models. Reversals: share of single-run pairings (one run of each recipe,
all $10\times10$ combinations, ties excluded) whose ordering is opposite to the ten-seed averages.}
\label{tab:seeds}
\begin{tabular}{lcccc}
\toprule
& Flickr30k & Reversals & COCO & Reversals \\
\midrule
R0 $-$ R1 & $+0.86$ [$+0.38$, $+1.34$] & 0\% & $+1.42$ [$+1.17$, $+1.68$] & 0\% \\
R0 $-$ R2 & $-0.28$ [$-0.79$, $+0.23$] & 27\% & $+0.33$ [$+0.10$, $+0.56$] & 8\% \\
R1 $-$ R2 & $-1.14$ [$-1.68$, $-0.60$] & 0\% & $-1.08$ [$-1.36$, $-0.81$] & 0\% \\
\bottomrule
\end{tabular}
\end{table}

Retraining the same recipe with a new seed moved R@1 by a standard deviation of 0.1--0.4 points, comparable to the
test-set noise for small changes to one model.

\textbf{Same-recipe checkpoints.} Two runs of one recipe produce different checkpoints, and those can genuinely differ.
On MSVD, a naive test declared two runs of the same recipe significantly different in 47\% and 56\% of pairs (one rate
per recipe), a grouped test in 0\% and 2\%. On Flickr30k and COCO, across 135 same-recipe pairs each, the naive test did
so in 8\% of pairs and the grouped test in 6\% and 4\%. These are rates at which the tests distinguish checkpoints, not
false-positive rates: establishing how often a test wrongly declares one recipe better needs experiments in which the
true answer is known, which this note does not run. They do show that a significant difference between two
checkpoints says little, on its own, about the recipes that produced them.

\subsection{Sensitivity to the retrieval pool}
Our intervals treat the gallery of candidate images as fixed and resample only which items serve as queries. Resampling
images as both queries and distractors, which also treats the gallery as a sample, widened intervals by a median of
0.7\% on Flickr30k and 5.5\% on COCO and changed 1 of 240 significance verdicts (16 zero-shot models, 120 pairs per
benchmark). This is a check on these two benchmarks, not a general result; smaller galleries may be more sensitive.

\section{What to do}
\begin{enumerate}\setlength{\itemsep}{1pt}
\item \textbf{Group queries by their source item.} For fixed checkpoints, compare outcomes on the same queries and
  compute the standard error with images, videos or scenarios as clusters.
\item \textbf{Report the observed improvement, its interval and the detectable difference.} The gap says what was
  observed, the interval how uncertain it is, and the detectable difference how large a gap the comparison could
  reliably detect. A non-significant result from an underpowered comparison does not show that two systems are
  equivalent. On Flickr30k, a 1--2 point gain between fine-tuned models needs an interval before it is claimed.
\item \textbf{Match the analysis to the claim.} A claim that a training recipe helps needs repeated training runs. If it
  should also hold for new test items, the analysis must count both training variation and test-item sampling, for
  example with a multi-bootstrap over seeds and items. Keep seeds paired when runs share randomness.
\end{enumerate}
We release \emph{retriewell} \ifpreprint(version 0.5.1, \texttt{pip install retriewell}; \toollink)\else(\toollink)\fi.
It reads standard run and relevance files or similarity matrices; computes grouped intervals and detectable differences;
separates checkpoint from recipe comparisons when several seeds are given, with paired or independent seeds; handles
two groupings that cut across each other, such as an item and its wording template \citep{cameron2011multiway}; and
plans how many seeds an experiment needs.

None of this argues for fewer queries per item. Paraphrases and multiple captions test whether a system is robust to
wording, and they remain useful for training. The fix is to count them correctly, and, for paraphrase benchmarks, to
report consistency across a scenario's wordings as a separate metric instead of folding it into the average.

\section{Related work}
\citet{miller2024} reports a similar effect in language-model evaluation, with clustered standard errors reaching 3.05
times the naive estimate on DROP; recent tools add clustered error bars and power analysis there \citep{errorbars2026,chandrahas2026evalci}. In
information retrieval, query variations for one topic differ widely \citep{bailey2016uqv100,culpepper2022topic},
significance tests treat topics as units \citep{urbano2019}, and test-set sizes have long been planned for power
\citep{webber2008power,sakai2016topicset}. Critiques of image and video retrieval benchmarks have focused on missing
relevance labels \citep{chun2022eccv,parekh2021cxc,wray2021semantic,rodriguez2023fire}; \citet{rodriguez2023fire}
estimate detectable differences by resampling captions as independent units. Some recent image--text retrieval work
already resamples whole source images when reporting intervals \citep{mao2026sparc}. Seed variance in image--text
retrieval is discussed by \citet{rao2022where} and \citet{chun2024pcmepp}. The distinction between claims about a
checkpoint and about a training procedure, and resampling seeds and test examples together, come from MultiBERTs
\citep{sellam2022multiberts}; \citet{bouthillier2021variance} split benchmark variance into training and data-sampling
sources. The statistical methods are established; this note contributes an empirical characterization of their effect
on the benchmarks, models and training runs studied here.

\section{Limitations}
We study four benchmarks, one of them video, and detectable differences depend on the model pairs evaluated. Our
fine-tuned models reach 76--80 R@1 on Flickr30k; stronger models may disagree less and have smaller detectable
differences. The seed results cover CLIP-style fine-tuning with ten seeds per recipe; other methods have been reported
to vary much more \citep{rao2022where,chun2024pcmepp}. We use the original relevance labels, which miss relevant
items, and expanded labels change measured scores. Intervals condition on a fixed gallery (checked on two benchmarks),
and detectable differences are normal approximations. The CASCADE analysis covers three systems and ranks 1{,}549 of
2{,}066 clips. We apply no correction for multiple comparisons \citep[see][]{carterette2012multiple}.

\section{Conclusion}
A retrieval benchmark can contain thousands of queries and still provide far fewer independent comparisons. On MSVD,
grouping captions by the video they describe made standard errors 3.4 times larger and changed several significance
conclusions. Where grouping matters less, small test sets and training randomness still make modest gains hard to
establish. Reporting uncertainty at the level of the claim, for a checkpoint or for a training recipe, helps readers
tell a promising result from one likely to hold on new test items and new training runs.

\subsection*{AI use statement}
We used an AI coding agent (Claude) to implement the analysis and training code, to propose experiment designs and
statistical checks, to help interpret results, to search the literature and to draft and edit the text, including this
revision. ChatGPT reviewed drafts and suggested revisions to the abstract and exposition. Research questions, the choice
of experiments and every reported claim were decided by the \theauthors, who reviewed all AI-assisted work. Experiment
rules were fixed in code before results were seen; statistical code was checked by simulation and by an independent
reimplementation; and the numbers in this version were re-checked against the stored result files. Responsibility for
the full content of this paper rests with the \theauthors.

\subsection*{Reproducibility statement}
Code, experiment rules and aggregate results are available at \codelink, and the tool at \toollink. Table~\ref{tab:seeds}
can be regenerated from stored per-caption results with \texttt{scripts/audit/seeds/table3.py -{}-check}. The benchmarks,
splits, models and statistics are described in the Setup section; COCO, Flickr30k, MSVD and the OpenCLIP checkpoints
are public. CASCADE data is available from NVIDIA under its licence and is not redistributed; this paper reports only
aggregate statistics from it.

\bibliography{refs}
\bibliographystyle{iclr2027_conference}
\end{document}